\documentclass[conference]{IEEEtran}
\usepackage{times}

\usepackage[numbers]{natbib}
\usepackage{multicol}
\usepackage[bookmarks=true]{hyperref}

\usepackage{amsmath,amsfonts}
\usepackage{algorithm}
\usepackage{array}
\usepackage[caption=false]{subfig}
\usepackage{textcomp}
\usepackage{stfloats}
\usepackage{url}
\usepackage{verbatim}
\usepackage{graphicx}
\usepackage{hyperref}
\usepackage{bbm}
\usepackage{tikz}
\usetikzlibrary{shapes,snakes}
\usetikzlibrary{automata, arrows, arrows.meta, positioning, calc}
\usepackage{tabularx}
\usepackage{graphicx} \usepackage{makecell}
\usepackage{booktabs}
\usepackage{pgfplots}
\usepackage{multirow}
\usepackage[numbers]{natbib}
\usepackage{float}

\usepackage{algorithm}
\usepackage{algpseudocode}
\usepackage{tcolorbox}
\usepackage{caption}
\usepackage{capt-of}

\usepackage{tikz}
\usetikzlibrary{arrows.meta, positioning, calc, backgrounds}
\definecolor{brandblue}{HTML}{3B82F6}
\definecolor{bgblue}{HTML}{EFF6FF}
\definecolor{brandgreen}{HTML}{B2CAA5} 
\definecolor{bggreen}{HTML}{F4F7F2}    
\definecolor{darkgreen}{HTML}{4A6B3C}  
\definecolor{brandgray}{HTML}{9CA3AF}  
\definecolor{darkgray}{HTML}{4B5563}   
\definecolor{brandorange}{HTML}{FFA600}
\definecolor{bgmask}{HTML}{F9FAFB}

\algnewcommand\algorithmicinput{\textbf{Input:}}
\algnewcommand\Input{\item[\algorithmicinput]}
\algnewcommand\algorithmicoutput{\textbf{Output:}}
\algnewcommand\Output{\item[\algorithmicoutput]}

\begin{document}

\title{Long-Horizon Online Planning via Temporal Hierarchical Diffusion}

\author{\authorblockN{Juyan Zhang\authorrefmark{1},
Rhys Newbury\authorrefmark{1},
Tin Tran\authorrefmark{1},
Hanna Kurniawati\authorrefmark{2},
Dana Kuli\'c\authorrefmark{1} and
Michael Burke\authorrefmark{1}}
\authorblockA{\authorrefmark{1}School of Electrical and Computer System Engineering, Monash University, Australia}
\authorblockA{\authorrefmark{2}School of Computing, Australian National University, Australia}}

\makeatletter
\let\THD@oldmaketitle\@maketitle
\renewcommand{\@maketitle}{%
  \THD@oldmaketitle
  \begin{center}
  \begin{minipage}{\textwidth}
    \centering
    \includegraphics[width=0.8\linewidth,trim=2cm 0cm 8cm 26cm,clip]{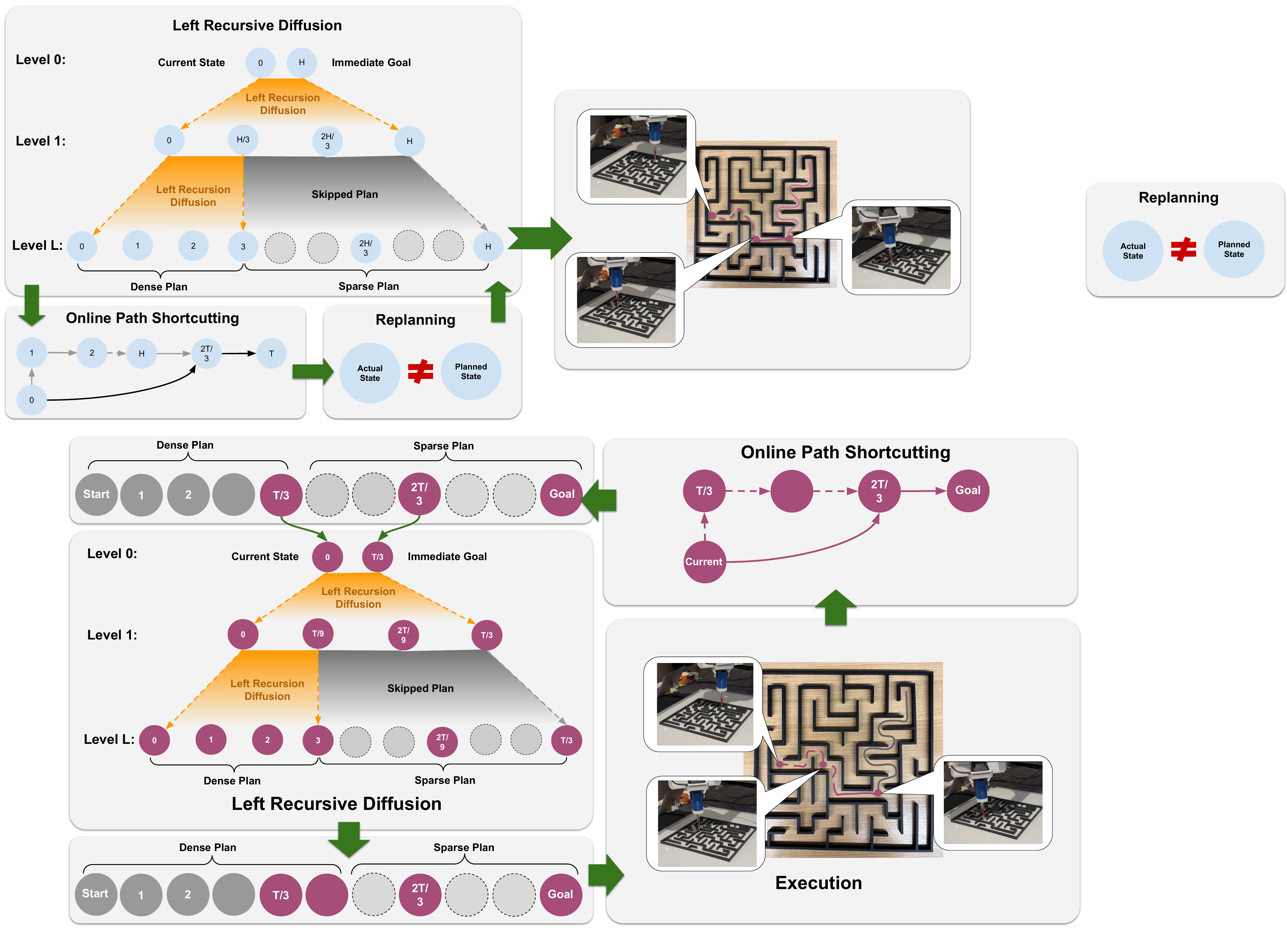}
    \def\@captype{figure}%
    \caption{Temporal Hierarchical Diffusion (THD) recursively generates waypoints between the current state and a future (sub)goal, refining only the immediate segment into a dense plan while sparse future waypoints keep it anchored to the goal. This enables long-horizon planning online within a fixed compute budget.}
    \label{fig:leading}
  \end{minipage}
  \end{center}
  \vspace{-3mm}}
\makeatother

\maketitle
\setcounter{figure}{1} 

\begin{abstract}
Learning to plan from demonstrations removes the need for hand-specified environment and robot models, with diffusion planners well suited because they capture multimodal trajectory data. However, generating long trajectories online with these planners is computationally expensive. This leads to methods that generate fixed-length trajectory segments sequentially instead, and rely on external goal-aware guidance, such as a value function, to complete long-horizon tasks. We introduce Temporal Hierarchical Diffusion (THD), a tree-structured diffusion planner that removes this reliance. THD first generates sparse waypoints to the goal, then left-recursively generates intermediate waypoints until the immediate segment is dense. The robot executes this dense segment while planning continues online, reusing previously generated waypoints as goals, so each planning step costs $\mathcal{O}(\log T)$ for a trajectory of length $T$. We examine whether THD generates valid plans and whether plan quality and efficiency are preserved without a value function. Without a value function, experiments show that THD outperforms other diffusion baselines on long-horizon 2D maze navigation. On a physical 7-DoF Franka Emika Panda, it plans in joint space at up to 160\,Hz and outperforms both flat and hierarchical diffusion baselines.
\end{abstract}

\IEEEpeerreviewmaketitle

\section{Introduction}

Long-horizon robot tasks require planners to reason over long sequences of decisions and to react to local conditions with low latency, while respecting the robot's kinematic and dynamic constraints. Learning to plan from demonstrations avoids hand-designed maps and physical models, and diffusion planners~\cite{janner2022planning,carvalho2025motion,chen2024simple,chen2024diffusion,yoon2025monte,dong2024diffuserlite} have become a popular choice, since they capture the multimodal structure of trajectory data and can be conditioned on additional context.

However, running existing diffusion planners online over long horizons is difficult, for flat and hierarchical planners alike. Most diffusion planners~\cite{janner2022planning,carvalho2025motion,chen2024diffusion,yoon2025monte,dong2024diffuserlite} generate one fixed-length segment, or chunk, at a time, execute it, and then generate the next. This flat approach has two problems. First, each segment sees only a local window, so staying on course toward the final goal requires an external signal such as a value function~\cite{dong2024diffuserlite} or goal-aware guidance~\cite{janner2022planning,yoon2025monte,chen2024diffusion} Second, generating the full trajectory at once would require a model with larger capacity, which increases decision-making latency and makes online replanning harder.

Hierarchical diffusion planners~\cite{chen2024simple,chen2026extendable} address the first problem by generating sparse subgoals and then filling in the trajectory between, so that each local segment is anchored to the goal. HM-Diffuser~\cite{chen2026extendable} extends this to a recursive, multi-level hierarchy within a single model. However, these methods produce the full dense plan, either in one pass~\cite{chen2024simple} or by expanding every level at each replanning step~\cite{chen2026extendable}. Their per-step cost still grows with the horizon, which limits online use.

We therefore seek to make hierarchical diffusion planning executable online. \textbf{T}emporal \textbf{H}ierarchical \textbf{D}iffusion (THD) organizes the trajectory as a $K$-ary tree: it first generates sparse waypoints spanning the entire horizon, then recursively fills in the first segment between consecutive waypoints, treating them as the start and goal of a shorter subproblem (Fig. \ref{fig:leading}). Unlike prior hierarchical planners, THD refines only the leftmost segment to full resolution and keeps the rest of the plan sparse. Previously generated waypoints are reused as goals as execution proceeds, so each planning step costs $\mathcal{O}(\log T)$ and the robot can act while the plan is still being completed.

We further extend THD with online path shortcutting, which lets the robot skip ahead in its plan: when the current state reaches a state planned for later, THD jumps directly to that state and continues executing from there. This improves path efficiency, particularly when the model has learned backtracking behavior from exploratory demonstrations.

\begin{figure*}[!htb]
\centering
\begin{tikzpicture}[
    x=1.4cm,
    y=0.6cm,
    base/.style={circle, draw, minimum size=7.5mm, font=\footnotesize, inner sep=1pt},
    startnode/.style={base, double, draw=brandblue, fill=bgblue, thick},
    goalnode/.style={base, double, draw=red!70!black, fill=red!5, thick},
    activenode/.style={base, draw=brandblue, fill=bgblue, thick, text=black},
    coarsenode/.style={base, draw=brandgray, fill=bgmask, text=darkgray},
    actionnode/.style={base, draw=darkgreen, fill=brandgreen, text=black, font=\footnotesize\bfseries},
    activeedge/.style={draw=brandblue, thick, -{Stealth[scale=0.9]}},
    lazyedge/.style={draw=brandgray, dashed, thick, -{Stealth[scale=0.9]}},
    actionedge/.style={draw=darkgreen, thick, -{Stealth[scale=0.9]}},
    descentedge/.style={draw=brandorange, dashed, thick, -{Stealth[scale=1.0]}}
]

    \node[startnode] (s0_0) at (0, 4.2) {$0$};
    \node[activenode] (s1_0) at (3, 4.2) {$\frac{1}{3}T$};
    \node[activenode] (s2_0) at (6, 4.2) {$\frac{2}{3}T$};
    \node[goalnode] (sg_0) at (9, 4.2) {$T$};
    
    \path[lazyedge] (s0_0) -- (s1_0);
    \path[lazyedge] (s1_0) -- (s2_0);
    \path[lazyedge] (s2_0) -- (sg_0);
    
    \node[left=0.6cm of s0_0, font=\small\bfseries, align=right, anchor=east] {Tree Level $l=0$\\(Global Anchoring)};

    \node[startnode] (s0_1) at (0, 2.1) {$0$};
    \node[activenode] (s1_1) at (1, 2.1) {$\frac{1}{3^2}T$};
    \node[activenode] (s2_1) at (2, 2.1) {$\frac{2}{3^2}T$};
    \node[activenode] (s1_0_1) at (3, 2.1) {$\frac{1}{3}T$};
    
    \node[activenode] (s2_0_1) at (6, 2.1) {$\frac{2}{3}T$};
    \node[goalnode] (sg_1) at (9, 2.1) {$T$};

    \path[lazyedge] (s0_1) -- (s1_1);
    \path[lazyedge] (s1_1) -- (s2_1);
    \path[lazyedge] (s2_1) -- (s1_0_1);
    \path[lazyedge] (s1_0_1) -- (s2_0_1);
    \path[lazyedge] (s2_0_1) -- (sg_1);

    \node[left=0.6cm of s0_1, font=\small\bfseries, align=right, anchor=east] {Tree Level $l=1$\\(Left Refinement)};

    \node[startnode] (s0_2) at (0, 0) {$0$};
    \node[activenode] (u0) at (0.33, 0) {$1$};
    \node[activenode] (u1) at (0.66, 0) {$2$};
    \node[activenode] (s1_1_2) at (1, 0) {$3$};
    
    \node[activenode] (s2_1_2) at (2, 0) {$6$};
    \node[activenode] (s1_0_2) at (3, 0) {$12$};
    \node[activenode] (s2_2_2) at (6, 0) {$\frac{2}{3}T$};
    \node[goalnode] (sg_2) at (9, 0) {$T$};

    \path[lazyedge] (s1_1_2) -- (s2_1_2);
    \path[lazyedge] (s2_1_2) -- (s1_0_2);
    \path[lazyedge] (s1_0_2) -- (s2_2_2);
    \path[lazyedge] (s2_2_2) -- (sg_2);

    \node[left=0.6cm of s0_2, font=\small\bfseries, align=right, anchor=east] {Leaf Level $l=L$\\(Dense States)};

    \path[descentedge] (s0_0) to[bend right=22] node[left, font=\tiny\bfseries, text=brandorange, xshift=-1pt] {Denoise} (s0_1);
    \path[descentedge] (s1_0) to[bend left=12] (s1_0_1);
    
    \path[descentedge] (s0_1) to[bend right=22] node[left, font=\tiny\bfseries, text=brandorange, xshift=-1pt] {Denoise} (s0_2);
    \path[descentedge] (s1_1) to[bend left=12] (s1_1_2);

    \begin{scope}[on background layer]
        \fill[bgblue, draw=brandblue!30, dashed, rounded corners=4pt] ($(s0_0.west)+(-0.25,0.5)$) rectangle ($(sg_0.east)+(0.25,-0.5)$);
        \fill[bgblue, draw=brandblue!30, dashed, rounded corners=4pt] ($(s0_1.west)+(-0.25,0.5)$) rectangle ($(sg_1.east)+(0.25,-0.5)$);
        \fill[bggreen, draw=brandgreen, dashed, rounded corners=4pt] ($(s0_2.west)+(-0.25,0.5)$) rectangle ($(sg_2.east)+(0.25,-0.5)$);
        
        \fill[gray!15, opacity=0.7, rounded corners=3pt] ($(s1_0_1.west)+(-0.1,0.4)$) rectangle ($(sg_1.east)+(0.15,-0.4)$);
        \fill[gray!15, opacity=0.7, rounded corners=3pt] ($(s2_1_2.west)+(-0.1,0.4)$) rectangle ($(sg_2.east)+(0.15,-0.4)$);

        \draw[decorate, decoration={brace, amplitude=6pt, mirror}, thick, darkgreen] 
        ($(s0_2.south west) + (0, -0.6)$) -- ($(s1_1_2.south east) + (0, -0.6)$) 
        node[midway, below=8pt, font=\footnotesize\bfseries, text=darkgreen] {Dense Plan};

        \draw[decorate, decoration={brace, amplitude=6pt, mirror}, thick, darkgray] 
        ($(s2_1_2.south west) + (0, -0.6)$) -- ($(sg_2.south east) + (0, -0.6)$) 
        node[midway, below=8pt, font=\footnotesize\bfseries, text=darkgray] {Sparse Plan};
    \end{scope}

\end{tikzpicture}
\caption{\textbf{Left-recursive inference in Temporal Hierarchical Diffusion (THD).} A long-horizon trajectory is decomposed into a tree with a fixed branching factor $K$; we use $K=4$ to illustrate left recursion, where $K$ is the number of nodes in each denoising call, including the start and goal states. \textbf{Nodes:} double-lined blue and red circles are the start state ($0$) and the goal state ($T$); single-lined blue circles are intermediate subgoals. \textbf{Edges:} horizontal paths show the temporal order of states in the plan; orange dashed arrows show the hierarchical \textit{denoising} descent. \textbf{Factorization:} to minimize online latency, THD spends its compute on recursively denoising only the leftmost segment. This yields a \textit{dense local plan} for immediate execution, while distant segments (gray masks) stay unexpanded as a lightweight \textit{sparse global plan}. Intuitively, we expect a trade-off in computational complexity and path quality depending on the branching structure.}
\label{fig:thd_left_recursion}
\vspace{-3mm}
\end{figure*}
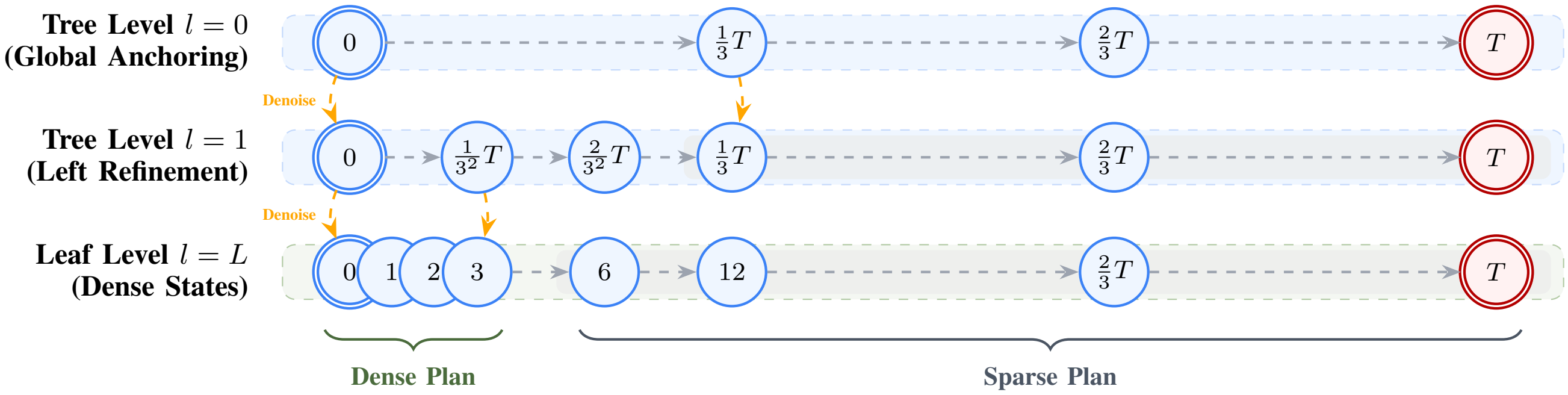

Sequential diffusion planners rely on a value or goal-aware function to carry long-term goal information, whereas THD's tree structure imposes it directly: each segment is generated between waypoints of a coarser plan. A key question is which of the two suits online long-horizon planning better.

We posit that THD enables online planning: by generating a trajectory as a tree rather than sequentially, it maintains long-horizon task success at a low decision time per step, because the tree learns the correlations between trajectory segments that sequential planners must obtain
from goal-aware guidance such as a value function.
We first test this main claim directly, then examine the quality of THD's paths and the conditions under which the claim holds:
\begin{itemize}
    \item \textit{H1~(Online planning): THD retains the task success of offline planning while generating plans online\footnote{We consider planning online if the decision time per step is short enough to update the plan at every execution step, within the control period.}.}
    \item \textit{H2~(Efficiency): THD generates paths comparable to guided baselines in trajectory length and total time.}
    \item \textit{H3~(Dimensionality \& Horizon): THD's task success remains stable as state dimensionality and task length increases.}
\end{itemize}

\section{Related Work}
\label{sec:related}

\paragraph*{Diffusion Planning}
Diffusion models learn to reverse a process that gradually corrupts data with Gaussian noise, and are trained with a denoising objective closely related to score matching~\cite{song2020score,efron2011tweedie}. Diffusion planners~\cite{janner2022planning,carvalho2025motion} apply these models to trajectories, and samplers such as DDIM~\cite{song2020denoising}, which we use, reduce the number of denoising steps; one-step models~\cite{geng2026mean,yin2024one,deng2026generative} require distillation or remain less competitive.

\paragraph*{Sequential Diffusion Planning}
Flat planners~\cite{janner2022planning,chen2024diffusion,yoon2025monte} generate a fixed-length sequence, steered by return conditioning, goal guidance or tree search~\cite{yoon2025monte}. Refining a long trajectory at every step is costly, and without dense guidance these planners often lose track of distant goals, while compressing trajectories with splines~\cite{carvalho2025motion} struggles with many turns. THD replaces the flat sequence with a recursive tree.

\paragraph*{Hierarchical Diffusion Planning}
DiffuserLite~\cite{dong2024diffuserlite} generates coarse-to-fine plans over a fixed window and selects candidates with a value function that carries the task information. Hierarchical Diffuser~\cite{chen2024simple} generates sparse subgoals and fills in the trajectory between them, and HM-Diffuser~\cite{chen2026extendable} extends this to a recursive multi-level hierarchy. Both generate the full dense plan, so their per-step cost grows with the horizon. THD shares the recursive structure but refines only the leftmost segment and reuses earlier waypoints as goals, giving $\mathcal{O}(\log T)$ decision time per step.

\section{Methodology}
\label{sec:method}

\begin{algorithm*}[t] 
    \caption{Training and Planning Algorithms} 
    \label{alg:wide_algo}
    
    \begin{minipage}[t]{0.44\textwidth}
        \textbf{Offline Training Algorithm}
        \begin{algorithmic}[1]
            \State \textbf{Input:} $K$ points to extract, Model $M_\theta$, Dataset $D$, Noise Schedule $\beta_t$
            \For{epoch in epochs}
                \State $\tau_0 \sim D$ 
                \State $\tau_s \leftarrow \text{RandomSegment}(\tau_0)$ 
                \State $l_s \leftarrow \text{len}(\tau_s)$
                \State \textbf{Step 1: Extract K waypoints}
                \State $\tau_s^K \leftarrow \text{quantile}(\tau_s, q=[0, \frac{1}{K-1}, \dots, 1])$ 
                
                \State \textbf{Step 2: Forward Diffusion (Noising)}
                \State $t \sim U(1, T)$ 
                \State $\epsilon \sim \mathcal{N}(0, I)$ 
                \State $h = \text{Normalize}(l_s)$
                \State $\tau_t^K = \sqrt{\bar{\alpha}_t} \tau_s^K + \sqrt{1 - \bar{\alpha}_t} \epsilon$ 
                \State \textbf{Step 3: Optimization}
                \State $\mathcal{L} = \nabla_\theta \| \epsilon - M_\theta(\tau_t^K, h, \tau_s[0], \tau_s[l_s]) \|_2^2$
                \State Update $\theta$ using $\nabla_\theta \mathcal{L}$
            \EndFor
            
    \end{algorithmic}
    \end{minipage}%
    \hfill 
    \begin{minipage}[t]{0.53\textwidth}
        \textbf{Online Planning Algorithm}
        \begin{algorithmic}[1]
            \State \textbf{Input:} Start state $s_0$, goal state $s_g$, diffusion model $M_\theta$, number of waypoints $K$, refinement levels $L$, Total execution steps T
            \State Initialize Plan $P \leftarrow$ $[(0, s_0), (T, s_g)]$
            \State Initialize $t \leftarrow 0$
            \While{$t < T$} 
                \State PathShortCutting($s_t$, $P$)
                \State Reinitialize $P$ with $[(t, s_t), (T, s_g)]$ if $s_t$ deviates from $P$
                
                \State Find the most recent goal $(M, S_M)$  in the global Plan $P$
                \State Initialize Local Plan $(s^{(0)}_0, s^{(0)}_K, T^{(0)}) \leftarrow (s_0, s_g, M - t)$
                \State \# Fill in Local Plan with diffusion model $M_\theta$
                \For{$l = 0$ to $L-1$}
                    \State $\{ s^{(l)}_1, \dots, s^{(l)}_{K-1} \} \sim M_\theta(s^{(l)}_0, s^{(l)}_K, T^{(l)})$
                    
                    \State $(s^{(l+1)}_0, s^{(l+1)}_K, T^{(l+1)}) \leftarrow (s^{(l)}_0, s^{(l)}_1, \frac{1}{K}T^{(l)})$
                \EndFor
            
                \State Obtain dense state sequence $\{s_0, s_1, \dots, s_{T^{L}}\}$
                
                \State Apply controller:
                $
                     u_t = f_\theta(s_{t+1}, s_t)
                $
            \EndWhile
        \end{algorithmic}
    \end{minipage}
\end{algorithm*}

\subsection{Problem Setting}
We assume a dataset $\mathcal{D} = \{\tau^{(i)}\}_{i=1}^N$ of state trajectories $\tau = \{s_0, \dots, s_T\}$ obtained from exploration or demonstrations. Given the current state $s_t$ and a distant goal $s_g$, the objective is to learn a generative model $M_\theta$ that synthesizes a feasible trajectory $\tau_{t:T}$ with $s_T = s_g$. Any two waypoints of a trajectory define a smaller instance of the same problem, with the earlier waypoint as the start and the later one as the goal. Applying this recursively yields a $K$-ary tree over time in which every level solves the same fixed-size subgoal-generation problem (Fig.~\ref{fig:thd_left_recursion}).

\subsection{Resolution-Aware Training}
To generate waypoints at any level of the tree, the model must know how much time is available between its boundary states. We therefore condition on a resolution $h$, the log-normalized number of steps $t$ that the demonstration takes between start and goal,
\begin{align}
    h = \frac{\log t - \log H_{min}}{\log H_{max} - \log H_{min}},
\end{align}
where $H_{min}$ and $H_{max}$ bound the segment lengths. During training, THD samples a random-length segment $\tau_s$ from the dataset and extracts $K$ uniformly spaced waypoints $\tau_s^K$, so the model sees many temporal resolutions. With $\tau_r^K = \sqrt{\bar{\alpha}_r} \tau_s^K + \sqrt{1 - \bar{\alpha}_r} \epsilon$ and $\epsilon \sim \mathcal{N}(0, I)$, the model is trained with
\begin{align}
    \mathcal{L} = \| \epsilon - M_\theta(\tau_r^K, r, h, \text{start}, \text{goal}) \|_2^2 .
\end{align}

\subsection{Hierarchical Left-Recursive Planning}
At inference (Alg.~\ref{alg:wide_algo}), THD initializes the boundary pair $(s^{(0)}_0, s^{(0)}_K) \leftarrow (s_0, s_g)$. At each of $L$ levels, the model generates waypoints $\{s^{(l)}_1, \dots, s^{(l)}_{K-1}\}$ between the current boundaries, and only the first segment $(s^{(l)}_0, s^{(l)}_1)$ becomes the boundary pair of the next level. The top level keeps the plan goal-aware, while the bottom level yields the dense states needed for execution, which reduces the cost of planning a length-$T$ trajectory from $\mathcal{O}(T)$ to $\mathcal{O}(\log T)$. As execution proceeds, the next waypoint already in the plan serves as the goal of a short local problem, so new plans stay consistent with earlier ones.

\paragraph{Replanning}
If the executed state $s_t$ deviates from the plan by more than a threshold, THD restarts the hierarchy from $s_t$ with the same goal $s_g$. Thanks to the left recursion, this costs only $\mathcal{O}(\log(T-t))$.

\paragraph{Path Shortcutting}
Plans learned from exploratory data can contain loops. At each cycle, the current state is compared in parallel with all future plan states (Fig.~\ref{fig:leading}); if one of these lies within a threshold, execution jumps to it and the intermediate segment is discarded. Since the plan holds only about $\log(T-t)$ states, this operation is cheap in computation.

\begin{table*}[!htb]
\centering
\renewcommand{\arraystretch}{1.0}\setlength{\tabcolsep}{4pt}
\resizebox{0.8\linewidth}{!}{%
\begin{tabular}{@{} l l l c c c c c c @{}}
\toprule
\textbf{Metric} & \textbf{Type} & \makecell[c]{\textbf{DF Replanning}} & \textbf{PMCTD-Replanning} & \makecell[c]{\textbf{DiffuserLite}} & \makecell[c]{\textbf{THD (Ours)}} & \makecell[c]{\textbf{THD-PS (ours)}} \\
\midrule

\multirow{3}{*}{\textbf{Success Rate}} 
 & Medium & 73\% (4\%) & \textbf{100\% (0\%)}  & 100\% & 100\% (0\%) & 100\% (0\%)  \\
 & Large & 60\% (5\%) & 98\% (3\%) & 26\% & \textbf{100\% (0\%)} & \textbf{100\% (0\%)} \\
 & Giant & 50\% (5\%) & 100\% (0\%) & 0\% & \textbf{100\% (0\%)} & \textbf{100\% (0\%)} \\
\midrule

\multirow{3}{*}{\makecell[l]{\textbf{Successful}\\\textbf{Execution}\\\textbf{steps}}} 
 & Medium & 225.48 (8.79) & 160.86 (2.98) & - & 230.80 (2.46) & \textbf{64.50 (1.67)} \\
 & Large & 390.23 (10.34) & 295.63 (5.47) & - & 341.84 (6.65) & \textbf{70.76 (1.96)}\\
 & Giant & 677.34 (23.43) & 597.33 (16.16) & - & 676.56 (5.44) & \textbf{301.98 (5.08)} \\
\midrule

\multirow{3}{*}{\makecell[l]{\textbf{Time}\\\textbf{Per}\\\textbf{Step (ms)}}} 
 & Medium & 17.18 (0.16) & 322.44 (14.97) & - & \textbf{9.71 (0.04)} & 21.46 (0.32) \\
 & Large & \textbf{16.04 (0.08)} & 172.28 (11.78) & - & 20.00 (0.09) & 50.97 (0.67) \\
 & Giant & 23.18 (0.08) & 563.99 (9.81) & - & \textbf{13.22 (0.06)} &  19.23 (0.09) \\
 \midrule

\multirow{3}{*}{\makecell[l]{\textbf{Wall}\\\textbf{Clock}\\\textbf{Time (s)}}}  
 & Medium & 3.82 (0.14) & 50.56 (2.47) & - & 2.24 (0.02) & \textbf{1.36 (0.02)} \\
 & Large & 5.08 (0.14) & 54.66 (5.31) & - & 6.83 (0.13) & \textbf{3.56 (0.07)} \\
 & Giant & 15.66 (0.52) & 332.85 (15.84) & - & 8.94 (0.08) &  \textbf{5.80 (0.10)} \\
 
\bottomrule
\end{tabular}%
}
\caption{Comparison with flat diffusion planners (OGBench PointMaze). DiffuserLite uses a goal-conditioned value function trained with value-only expectile regression (as in IQL) and a proportional controller; its timings were not measured.}
\label{tab:Flat_performance_results_Maze2D}
\vspace{-4mm}
\end{table*}

\begin{table}[!htb]
\centering
\renewcommand{\arraystretch}{1.1}\setlength{\tabcolsep}{4pt}

\begin{tabular}{@{} l l c c c @{}}
\toprule
\textbf{Metric} & \textbf{Type} & \makecell[c]{\textbf{PMCTD (2D)}} & \makecell[c]{\textbf{FMCTD (2D)}} & \makecell[c]{\textbf{THD} \\\textbf{(2D)}} \\
\midrule

\multirow{3}{*}{\makecell[l]{\textbf{Success}\\\textbf{Rate}}}
 & Medium & \textbf{97.3\%} & 94.7\% & 96\% \\
 & Large & 81.3\% & 80\% & \textbf{92\%} \\
 & Giant & \textbf{86.7\%} & 82.7\% & 78\% \\
\midrule

\multirow{3}{*}{\makecell[l]{\textbf{Successful}\\\textbf{Execution}\\\textbf{steps}}}
 & Medium & \textbf{224} & 227 & 251 \\
 & Large & 396 & \textbf{390} & 436 \\
 & Giant & \textbf{688} & 689 & 979 \\
\midrule

\multirow{3}{*}{\makecell[l]{\textbf{Time}\\\textbf{Per}\\\textbf{Step (ms)}}}
 & Medium & - & - & \textbf{49.5} \\
 & Large & - & - & \textbf{48.2} \\
 & Giant & - & - & \textbf{53.8} \\
\midrule

\multirow{3}{*}{\makecell[l]{\textbf{Wall}\\\textbf{Clock}\\\textbf{Time (s)}}}
 & Medium & - & - & \textbf{12.5} \\
 & Large & - & - & \textbf{21.2} \\
 & Giant & - & - & \textbf{55.8} \\

\bottomrule
\end{tabular}%
\caption{Performance on OGBench AntMaze navigation. Reported by the MCTD~\cite{yoon2025monte}. THD (2D) and both MCTD variants plan the ant's $(x,y)$ position and are executed with MCTD's Diffusion-QL controller. Time per step includes planning, control and simulation.}
\label{tab:antmaze}
\vspace{-6mm}
\end{table}

\section{Experiments}
\label{sec:experiments}

\paragraph{Environment} We evaluate THD on standard long-horizon PointMaze and AntMaze navigation tasks of increasing complexity from D4RL~\cite{fu2020d4rl} and OGBench~\cite{ogbench_park2025}. To separate planning quality from controller effects, we also implement a central pattern generator (CPG) controller for AntMaze and a PD controller for PointMaze, in addition to the learned controllers used by the baselines.

To directly test THD on high-dimensional and long horizon tasks requiring an increasing number of planning steps, we introduce a PandaMaze task, where a Panda arm is required to traverse 2D mazes. Here, we generate joint angle trajectories of length 2,000 steps in a 12 x 12 maze (Pandamaze-Giant). Plans are generated in joint angle space as a test of the model's planning capabilities in high dimensional settings. In addition, a real robot version of PandaMaze-Giant is used to validate simulations.

\paragraph{Baselines} Several baselines are considered including Diffusion Forcing (DF)~\cite{chen2024diffusion}, a semi-autoregressive planner; Monte Carlo Tree Diffusion (MCTD)~\cite{yoon2025monte}, a system-2 planning baseline which adds tree search to DF; the two-level Hierarchical Diffuser (SHD)~\cite{chen2024simple}; and DiffuserLite~\cite{dong2024diffuserlite}, which we adapt to multi-goal mazes with a goal-conditioned value $V(s,g)$ while keeping its value-conditioned top level. 

\paragraph{Metrics} The success rate (reaching the goal without failure within the step limit), the number of execution steps in successful episodes, the time per step which consists of planning, control and simulation time, and the wall-clock time to reach the goal are computed to test hypotheses.

\begin{table*}[t]
\centering
\renewcommand{\arraystretch}{1.3}
\resizebox{0.8\textwidth}{!}{%
  \begin{tabular}{@{} l c c c c c c c @{}}
  \toprule
   \textbf{Metric} & \textbf{Type} & \textbf{DF} & \textbf{PMCTD} & \textbf{DiffuserLite} & \textbf{SHD} & \textbf{THD} & \textbf{THD-PS} \\
  \midrule
  {\textbf{Successful Rate}}  & Giant & 16\% (5\%) & 4\% (3\%) & 22\% & 52\% (7\%) & \textbf{92\% (4\%)} & \textbf{92\% (4\%)} \\
  \hline
  {\textbf{Successful Execution steps}} & Giant
   & 826.25 (199.53) & 1314.0 (480.0) & - & \textbf{544.30 (76.01)} & 811.28 (82.23) & 649.70 (60.49) \\
  \hline
  {\textbf{Time per step (ms)}}  & Giant & 41.62 (0.3) & 323.00 (252.99) & - & - & \textbf{14.27 (1.64)} & 18.78 (2.00) \\
  \hline
  {\textbf{Wall Clock (s)}}  & Giant & 34.08 (8.05) & 545.85 (487.47) & - & 16.22 (2.14) & \textbf{9.25 (0.97)} & 10.01 (0.94) \\
  \bottomrule
  \end{tabular}}
\caption{Performance on PandaMaze. DiffuserLite timings were not measured.}
\label{tab:performance_results_Pandamaze}
\end{table*}

\begin{figure}[t]
\centering
\includegraphics[width=0.85\linewidth]{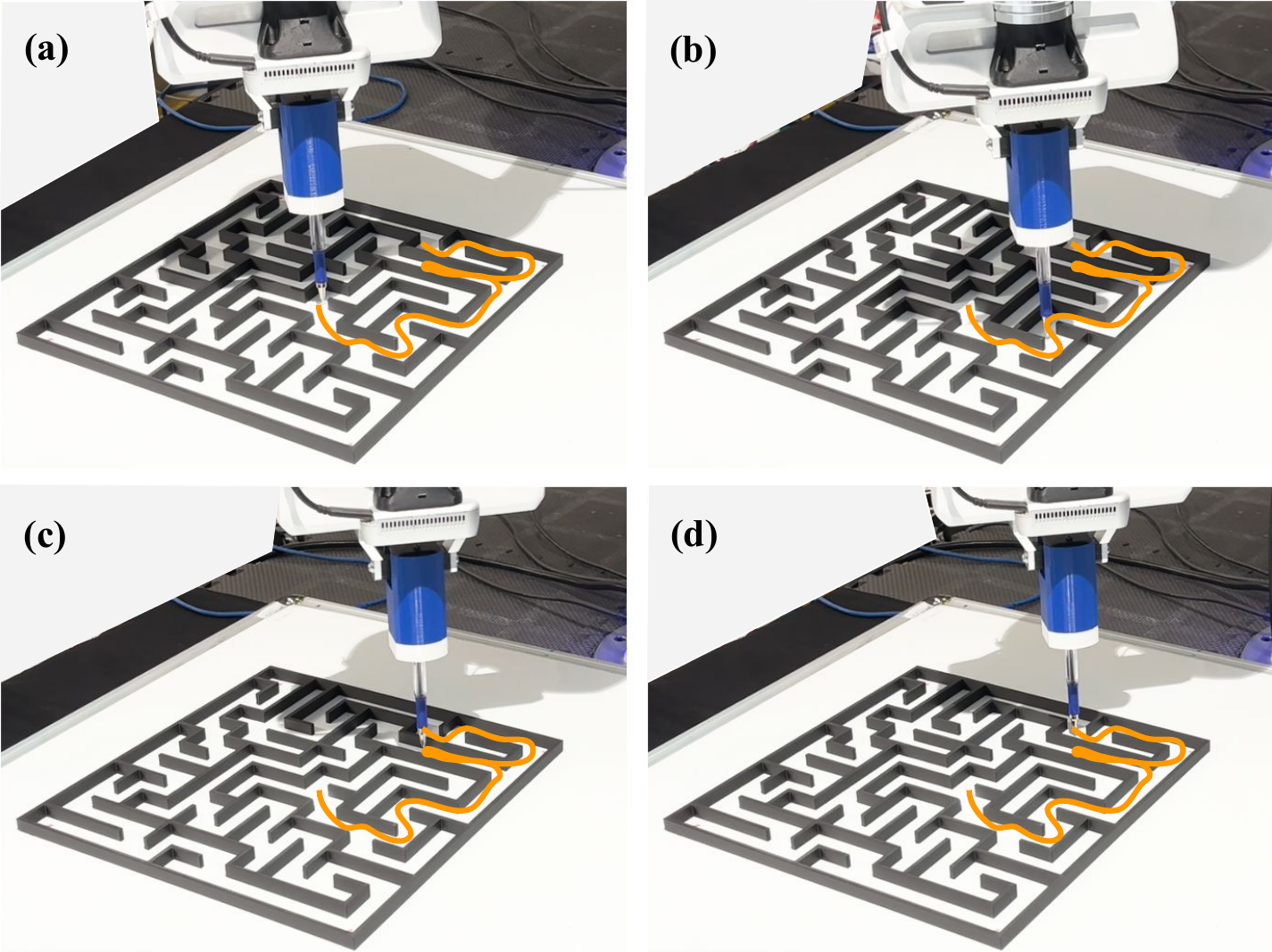}
\caption{Physical deployment on a Franka Panda: (a)--(d) snapshots of the
  pen-holding end-effector tracing the maze over time.}
\label{fig:maze_execution}
\end{figure}

\begin{table}[t]
\centering
\renewcommand{\arraystretch}{1.0}\setlength{\tabcolsep}{4pt}
\resizebox{\linewidth}{!}{%
\begin{tabular}{@{} l l l c c c c c c @{}}
\toprule
\textbf{Metric} & \textbf{Type} & \makecell[c]{\textbf{SHD}} & \makecell[c]{\textbf{THD}} & \makecell[c]{\textbf{THD-PS}} \\
\midrule

\multirow{3}{*}{\textbf{Success Rate}} 
 & Umaze & 100\% (0\%) & 100\% (0\%) & \textbf{100\%} (0\%) \\
 & Medium & 98\% (1\%) & 98\% (1\%) & \textbf{100\%} (0\%) \\
 & Large & 90\% (3\%) & 98\% (2\%) & \textbf{96\%} (2\%) \\
\midrule

\multirow{3}{*}{\makecell[l]{\textbf{Successful}\\\textbf{Execution}\\\textbf{steps}}} 
 & Umaze & \textbf{96.2 (6.67)} & 104.60 (8.28) & 99.35 (8.10) \\
 & Medium & 220.99 (4.89) & 200.70 (19.29) & \textbf{191.35 (12.80)} \\
 & Large & 354.89 (3.99) & 315.29 (9.57) & \textbf{305.57 (2.90)} \\
\midrule

\multirow{3}{*}{\makecell[l]{\textbf{Time}\\\textbf{per}\\\textbf{steps (ms)}}} 
 & Umaze & - & \textbf{25.45 (6.01)} & 25.62 (6.00) \\
 & Medium & - & 25.24 (8.65) & \textbf{9.84 (0.16)} \\
 & Large & - &\textbf{ 22.40 (3.53)}& 24.98 (4.27) \\
 \midrule

 \multirow{3}{*}{\makecell[l]{\textbf{Wall}\\\textbf{Clock}\\\textbf{Time (s)}}} 
 & Umaze & - & 1.76 (0.13) & \textbf{1.70 (0.14)} \\
 & Medium & - & 1.90 (0.17) &  \textbf{1.85 (0.11)} \\
 & Large & - & 5.51 (0.16) & \textbf{5.32 (0.06)} \\
 
\bottomrule
\end{tabular}%
}
\caption{Comparison with a hierarchical baseline on D4RL PointMaze.}
\label{tab:Hier_performance_results_Maze2D}
\end{table}

\section{Results}

\subsection{\textit{H1}: Online Planning Performance}
As shown on the PointMaze and AntMaze environments (Table~\ref{tab:Flat_performance_results_Maze2D} and Table~\ref{tab:antmaze}), THD matches the success rate of PMCTD, the strongest baseline, while its time per step is far shorter. On PandaMaze-Giant (Table~\ref{tab:performance_results_Pandamaze}), THD reaches 92\% success against 52\% for the best baseline, at 14.3\,ms per step compared with 41.6\,ms for DF and 323\,ms for PMCTD.

THD is also deployed on a physical Panda robot, which must navigate a 2D giant maze without collisions while THD plans in the 7-DoF joint space. Here, THD left-recursively generates a dense joint-space trajectory segment, which a proportional position controller converts into velocity commands. THD plans in 6\,ms on average ($\approx$160\,Hz), and 7\,ms ($\approx$140\,Hz) with path shortcutting\footnote{Physical deployment uses PyTorch compile, which is not used in simulation to keep comparisons fair.}. THD succeeded in all five trials, with and without path shortcutting, on unseen start-goal pairs.

These results support \textit{H1}: THD succeeds as often as planners that generate the full trajectory offline, while running online at low latency.

\subsection{\textit{H2}: Path efficiency in trajectory length and total time}

Table~\ref{tab:Flat_performance_results_Maze2D} shows that \textit{H2} is partly supported. THD needs more execution steps than PMCTD so produces a less efficient path. Without a value function or the goal-aware guidance that PMCTD uses, THD inherits suboptimal behavior in its demonstrations and completes the tasks using longer paths. In total time, however, THD has the lowest time per step on Medium and Giant environments and, with path shortcutting, the lowest wall-clock time on all three mazes. Fast execution therefore compensates for suboptimal plans.

Online path shortcutting reduces both the execution steps and the total time at the cost of a longer decision cycle. However, this improvement saturates, since shortcutting can only remove detours that the plan already contains. An optimal path would require information about future states.

On AntMaze with 2D planning (Table~\ref{tab:antmaze}), THD matches or exceeds PMCTD on the medium and large mazes but falls behind on the giant maze. Our ablations attribute this gap to the Diffusion-QL controller rather than to the plans: the controller is trained on near-optimal subgoal sequences and overshoots backtracking segments that THD inherits from exploratory demonstrations. With a goal reaching central pattern generator (CPG) controller, THD reaches 98\% on the giant maze, comparable to PMCTD with the same controller (96\%). THD's plans are therefore feasible, but can be harder for less robust learned controllers to execute.

\subsection{\textit{H3}: Task horizon and state dimensionality}
As the benchmark complexity scales with dimensionality and planning horizon, THD's success holds. Across maze sizes, the sequential planners DF and DiffuserLite degrade in performance as the task horizon grows, whereas THD remains steady (Table~\ref{tab:Flat_performance_results_Maze2D} and Table~\ref{tab:antmaze}). In joint space on PandaMaze-Giant (Table~\ref{tab:performance_results_Pandamaze}), THD outperforms all baselines in success rate and decision latency, though it needs more execution steps than SHD, an offline hierarchical planner. This supports \textit{H3} for the task lengths typical of standard benchmarks.

\section{Conclusion}
\label{sec:conclusion}

We presented Temporal Hierarchical Diffusion (THD), a tree-structured plan generator that balances fast local generation against long horizon trajectory anchoring. The key idea is to treat the temporal dimension of a trajectory as a $K$-ary tree and use left-recursive factorization to keep coarse global waypoints and dense local actions consistent at $O(\log T)$ cost per planning step. Results show that THD solves long-horizon mazes without value functions or goal guidance, online and in real-time on simulated and real robots. 

\bibliographystyle{plainnat}
\bibliography{references}

\end{document}